\documentclass[runningheads]{llncs}
\usepackage[T1]{fontenc}
\usepackage{microtype}
\usepackage{amsmath}
\usepackage{amssymb}
\usepackage{booktabs}
\usepackage{graphicx}
\usepackage{xcolor}
\usepackage{tabularx}
\usepackage{enumitem}
\usepackage[hidelinks]{hyperref}
\usepackage{cleveref}
\graphicspath{{figures/}}
\setlist{nosep,leftmargin=*}

\newcommand{\pk}{pass@1}

\newcommand{\PSGB}{PSGB}

\begin{document}

\title{Verified Numerics from Natural Language: Teaching a Small Language Model to Write Groundwater-Flow Solvers}
\titlerunning{Verified Numerics from Natural Language}

\author{Binyao Guo\orcidID{0009-0004-9170-2370}\thanks{Corresponding author.} \and
Honghui Du\orcidID{0009-0001-2177-7906}}
\authorrunning{B. Guo and H. Du}
\institute{Department of Civil, Environmental, and Geo- Engineering, University of Minnesota,\\
Minneapolis, MN 55455, USA\\
\email{guo00544@umn.edu}}

\maketitle

\begin{abstract}
Large language models (LLMs) can write simulation code, yet a solver that runs may still converge at the wrong
rate or to the wrong answer. We show that a small open model learns to write correct solvers from plain-English
problem statements when it is trained on cheap, programmatically generated and numerically verified data. For
two-dimensional steady Darcy flow with heterogeneous and anisotropic conductivity, wells and mixed boundary
conditions, a generator produces problems with second-order finite-volume solvers, and a convergence verifier runs
every solver on two grids and checks its error and observed order. On 2000 correct and 1857
mutant runs the verifier rejects no correct solver and accepts 0.5\% of mutants, where execution and
mass-balance checks accept over 94\%. Qwen3-8B fine-tuned on 2000 verified solvers passes 99.7{\scriptsize$\pm$0.3}\% of
in-distribution and 99.8{\scriptsize$\pm$0.3}\% of held-out-combination test problems, level with GPT-6.2 Sol, in one local pass of
about 1000 tokens; untuned, it writes no passing solver. Minimal pairs that change one physical fact in the wording show what
the trained model still misreads: it solves both problems of 45{\scriptsize$\pm$1}\% of pairs and writes the same source
sign whether a well injects or extracts water. Replacing a quarter of the training problems by paraphrases and
minimal pairs raises this to 87\% with no loss of test accuracy. Corrupted training targets show which
generator errors the verifier must catch: the model absorbs mixed errors in half of its targets but learns a single
bug repeated in half of them.
\end{abstract}

\section{Introduction}
\label{sec:intro}

A groundwater engineer who needs the drawdown of two pumping wells in a layered aquifer, with a river on one side
and impermeable rock on the other, needs a solver for steady Darcy flow. Writing a correct one takes numerical
care. The conductivity jumps between layers and must be averaged harmonically at the cell faces, a pumping well
enters the equation as a negative source, and a fixed head on the boundary lies half a cell away from the nearest
unknown. A language model that turned a plain-English description of the aquifer into such a solver would save
the engineer this work.

Small open models do not do this out of the box. Qwen3-8B, which runs on a single GPU, writes no passing solver for our test
problems without training, and passes 73.5\% with two worked examples in the prompt. The typical bugs are hard
to see. A solver that averages the conductivity arithmetically runs and returns a smooth head field, but its error
falls only at first order; a solver with a flipped well sign converges cleanly to the solution of a different
problem. Execution, residual and mass-balance checks, the usual ways of scoring generated
code~\cite{chen2021codex,li2025codepde}, accept 94--100\% of such solvers. Large API models such as GPT-6.2 Sol
solve nearly every problem, but they run remotely and cost \$20.2 per thousand solved problems.

\begin{figure}[t]
\centering
\includegraphics[width=\textwidth]{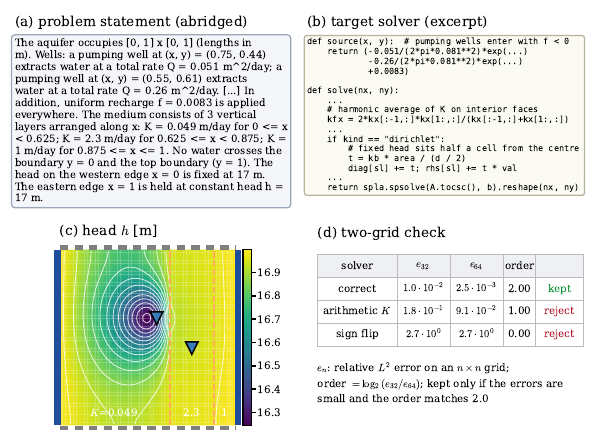}
\caption{One training example. (a)~The generator states the problem in English; (b)~it renders a second-order
finite-volume solver (comments added for the figure); (c)~the head field this solver returns, with fixed heads on
the west and east edges (blue), no-flow edges (grey dashes) and the two pumping wells; (d)~the verifier runs the
solver on two grids. The correct solver keeps its error small and falls at second order. The same solver with
arithmetic face averaging converges at first order, and with a flipped source sign it does not converge to this
problem; both are rejected.}
\label{fig:example}
\end{figure}

\Cref{fig:example} follows one problem through our pipeline. A generator samples an aquifer, here three vertical
layers, two pumping wells, uniform recharge, fixed heads on two edges and no flow across the other two, and states
it in English. It also renders a finite-volume solver for the same problem. A verifier runs the solver on a
$32\times32$ and a $64\times64$ grid and compares both results with an accurate reference solution. The solver is
kept only if its error is small on both grids and falls at the rate of a second-order scheme, by a factor of four
when the cell size halves. We generate 2000 problems this way and fine-tune Qwen3-8B to map each statement to its
verified solver, a cheap source of training data that is correct by construction~\cite{gunasekar2023textbooks}.

The fine-tuned model writes a passing solver for 99.7{\scriptsize$\pm$0.3}\% of test problems drawn like the training problems
(in-distribution, ID) and for 99.8{\scriptsize$\pm$0.3}\% of problems that combine conductivity, source and boundary features never
seen together in training (out-of-distribution, OOD). GPT-6.2 Sol scores 100.0/99.5\%; our model
reaches the same level locally with about 1000 generated tokens per problem. To check what the model reads from the
text, we built pairs of problems that differ in one physical fact, for example a well that injects instead of
extracts water, or heads given in feet instead of metres. The model solves both problems of only 45{\scriptsize$\pm$1}\%
of such pairs, and on the sign pairs it writes the same source sign for both statements 98\% of the
time. It has learned the fixed phrases of the generator in place of their physical meaning. Replacing a quarter of
the training problems by reworded problems and such pairs raises the share of solved pairs to 87\%
with no loss on the ID and OOD tests.

\paragraph{Contributions.}
\begin{enumerate}[label=C\arabic*.]
\item A data pipeline with a two-grid convergence verifier (\Cref{sec:task}). The verifier rejects none of
      2000 correct solver runs and accepts 0.5\% of 1857 single-bug mutants.
\item A fine-tuned 8B model that writes passing solvers for 99.7{\scriptsize$\pm$0.3}/99.8{\scriptsize$\pm$0.3}\% of ID/OOD problems on a local
      GPU (\Cref{sec:e1}).
\item The Physical Semantic Grounding Benchmark (\PSGB), 350 problems each paired with a reworded and a minimally
      edited statement, and a training-data change that raises solved edited pairs from 45{\scriptsize$\pm$1}\% to
      87\% (\Cref{sec:psgb}).
\item Measurements of which training-target errors the model learns: mixed errors in up to half of the targets
      leave test accuracy unchanged, and one bug in half of them is reproduced on nearly every problem
      (\Cref{sec:e4}).
\end{enumerate}

\section{Related Work}
\label{sec:related}

CodePDE~\cite{li2025codepde} studies inference-time strategies for LLM-generated PDE solvers and scores them against
reference outputs, and PDEBench~\cite{takamoto2022pdebench} benchmarks neural PDE surrogates against numerical
references. FEABench~\cite{mudur2025feabench} evaluates agents that drive a finite-element package from text.
ALL-FEM~\cite{deotale2026allfem} fine-tunes models on verified FEniCS scripts, a recipe close to the one whose effect
we analyse here, and Hamdi et al.~\cite{hamdi2026scientific} stress independent numerical verification of generated
finite-element code. Our verifier applies the code-verification practice of
observed-order tests and manufactured solutions~\cite{roache1998verification,oberkampf2002verification,salari2000mms,roy2005review}.
Program-aided reasoning~\cite{gao2023pal} and semantic parsing~\cite{shin2021constrained} map text to an executable
representation, as our structured-parsing interface does. Minimal pairs~\cite{warstadt2020blimp}, contrast
sets~\cite{gardner2020contrast} and counterfactually augmented data~\cite{kaushik2020cad} probe and train whether a
model responds to the parts of the input that matter; \PSGB{} applies this design to physical statements whose
meaning is decided by a numerical solution. Our inference-time baseline is an execute-and-repair
loop~\cite{chen2023selfdebug,madaan2023selfrefine}.

Most machine learning for PDEs learns a solution map or places a network inside a solver. Guo et al.~\cite{guo2025hano}
learn the response of path-dependent materials with a history-aware neural operator, a data-driven constitutive
model. Du et al. couple neural networks with meshfree discretisations in differentiable hybrid
solvers~\cite{du2024nim,du2025dnim}, extend this to GPU-accelerated Lagrangian simulation and geophysical inverse
modelling~\cite{du2026jaxmpm} and to inverse wave design in heterogeneous media~\cite{du2026jaxwave}, and model
density-driven porous-media flow for CO$_2$ sequestration with physics-informed networks~\cite{du2023co2pinn}. These
methods return a field, a material model or a trained network; the models in this paper write a finite-volume
solver that the convergence verifier checks directly.

\section{Problems, Verifier and Training Data}
\label{sec:task}

\begin{figure}[t]
\centering
\includegraphics[width=\textwidth]{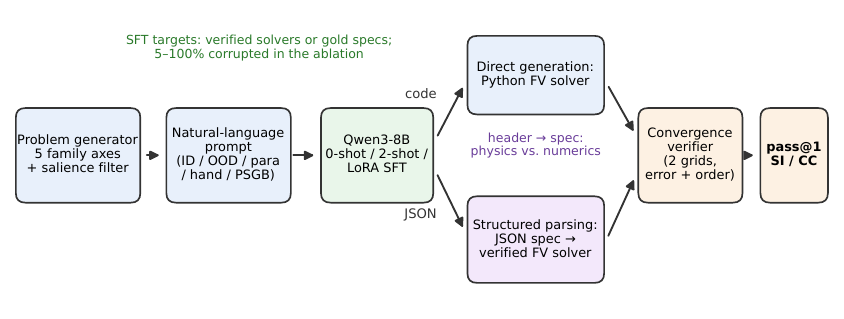}
\caption{Pipeline. Generated problems are rendered as English prompts. The model writes either a finite-volume
solver (direct generation) or a JSON specification executed by a verified solver (structured parsing). One verifier
scores both; the specification read from a solver's header separates physics errors from numerical errors.}
\label{fig:pipeline}
\end{figure}

\begin{figure}[t]
\centering
\includegraphics[width=\textwidth]{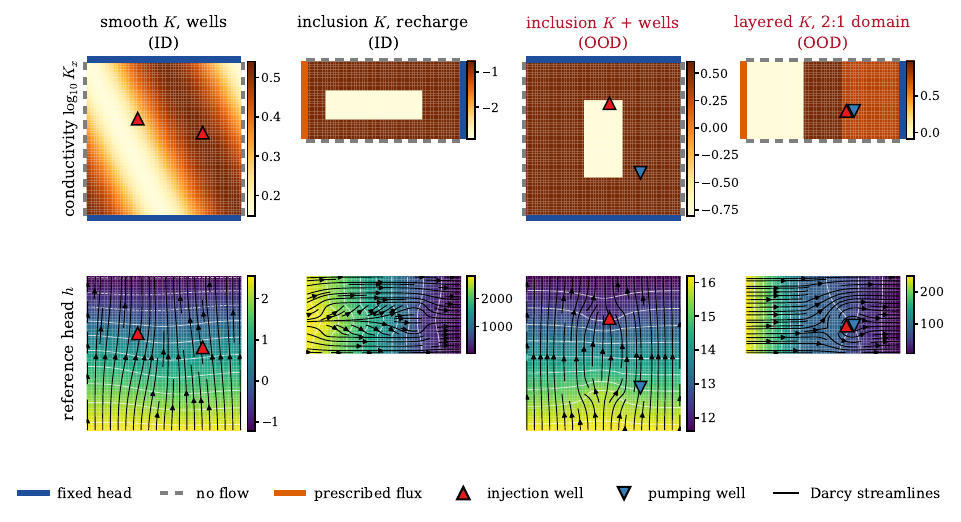}
\caption{Example test problems. Top: conductivity $\log_{10}K_x$ with boundary types on the domain edges and wells.
Bottom: reference head $h$ with contours and Darcy streamlines $\mathbf{q}=-K\nabla h$. The two OOD problems combine
ingredients that never co-occur in training (inclusion with wells; layered conductivity on a non-square domain).}
\label{fig:domains}
\end{figure}

\paragraph{Problems.} Each prompt states $-\nabla\cdot(K\nabla h)=f$ on $[0,L_x]\times[0,L_y]$ in plain English.
A generator samples five axes: conductivity (constant, smooth, layered, inclusion, anisotropic
$\mathrm{diag}(K_{xx},K_{yy})$), sources (recharge, evaporation, Gaussian wells, smooth or manufactured), boundary
conditions (fixed head, no-flow, prescribed flux), domain (squares and rectangles, optionally in physical units), and
reference solution (exact manufactured solution or Richardson-extrapolated fine-grid reference). The test-OOD split
holds out three combinations (inclusion\,+\,wells, anisotropic\,+\,mixed flux, layered\,+\,rectangle); every single
ingredient occurs in training. A salience filter keeps a problem only if removing each tested ingredient changes the
solution by at least 2\%, so that ignoring an ingredient cannot pass. Splits are train 2000, test-ID 200 and
test-OOD 200. We also evaluate LLM-paraphrased test prompts (191 ID, 154 OOD retained after a two-judge equivalence
filter) and 30 independently constructed problems with unfamiliar wording (\emph{hand}). \pk{} is the fraction of
problems whose single greedy answer passes the verifier. \Cref{fig:domains} shows four test problems with their
conductivity fields, boundary conditions, wells and reference heads.

\subsection{A Calibrated Convergence Verifier}
\label{sec:verifier}

A candidate solver is run on grids $N_1$ and $N_2=2N_1$ ($32\times32$ on the unit square, scaled with the aspect
ratio). On grid $k$, let $h_k$ be the candidate's head, $t_k$ the true head and
$e_k=\|h_k-t_k\|_2/\|t_k-\bar t_k\|_2$ the $L^2$ error relative to the variation of $t_k$ about its mean $\bar t_k$;
let $s_k$ be the same error for correct schemes on
that grid (the larger of the reference solver's error and that of a block-averaged $2\times$ reference), and
$p=\log_2(e_1/e_2)$ the observed order with $p_\mathrm{ref}$ that of the reference. The candidate \textbf{passes} iff
\begin{equation}
\begin{aligned}
&e_k\le\max(10\,s_k,10^{-4})\quad(k=1,2)\quad\text{and}\\
&\bigl[\,e_2\le\max(1.5\,s_2,10^{-4})\quad\text{or}\quad p\ge p_\mathrm{ref}-0.15\,\bigr].
\end{aligned}
\label{eq:verifier}
\end{equation}
The first condition bounds the error. The second accepts a fine-grid error as small as a correct scheme's outright
and requires any larger error to decay at the reference order. Code is checked against an import allow-list and run
in an isolated subprocess with memory and time limits.

\begin{figure}[t]
\centering
\includegraphics[width=0.72\textwidth]{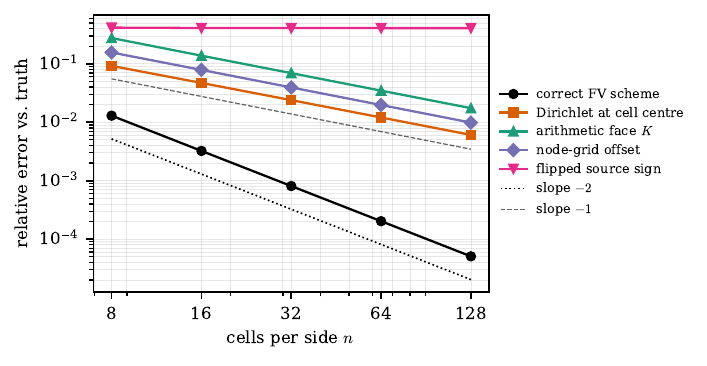}
\caption{Grid convergence on a layered-conductivity test problem with mixed boundaries: $L^2$ error relative to the
variation of the true head for the correct finite-volume scheme and four single-bug mutants.}
\label{fig:convergence}
\end{figure}

\paragraph{Calibration.} Five independently written correct implementations (vectorised, explicit loops, ghost
cells, quadratic-extrapolation Dirichlet, $2\times$ sub-grid) on 400 problems give 2000 runs. Seven single-bug
mutants (arithmetic or point-sampled face conductivity, Dirichlet value at the cell centre or a full cell away,
flipped flux or source sign, node-centred grid) give 1857 runs in which the bug changes the error by more
than 5\%. \Cref{tab:verifier} scores alternative rules. Execution and physics-style checks (residual of the
reference operator, global mass balance, thresholds set to the maximum over correct runs) accept almost every
mutant, because a wrong but consistent scheme satisfies its own discrete equations. Fixed tolerances trade false
rejections against false acceptances. A $10\times$ error bound on one or two grids accepts 111 mutants,
mostly Dirichlet-placement and node-grid bugs whose error is small on coarse grids but decays at first order; the order
clause rejects them, leaving 10 acceptances, all within $1.42\times$ the error of a correct scheme. A
single-grid bound of $1.5s$ reaches the same false-acceptance count only by rejecting 12 correct runs.
\Cref{fig:convergence} shows the mechanism on one layered test problem: the correct scheme converges at second
order, three discretisation mutants at first order, and the flipped source sign converges to a solution 41\% away
from the truth.

\begin{table}[t]
\centering\small
\caption{Verifier ablation: false rejections (FR) on 2000 correct runs and false acceptances (FA) on
1857 mutant runs.}
\label{tab:verifier}
\setlength{\tabcolsep}{6pt}
\begin{tabular}{@{}lrr@{\hspace{18pt}}lrr@{}}
\toprule
Acceptance rule & FR\,\% & FA\,\% & Acceptance rule & FR\,\% & FA\,\% \\
\midrule
Execution only & 0.0 & 100.0 & One grid, $e\le10s$ & 0.0 & 6.0 \\
Operator residual & 0.0 & 97.0 & One grid, $e\le1.5s$ & 0.6 & 0.5 \\
Mass balance & 0.0 & 94.2 & Two grids, $e_k\le10s_k$ & 0.0 & 6.0 \\
Fixed $e_2\le10^{-2}$ & 0.6 & 10.3 & Order only & 1.7 & 2.2 \\
Fixed $e_2\le10^{-3}$ & 10.8 & 0.3 & \textbf{Eq.~(\ref{eq:verifier}) (ours)} & \textbf{0.0} & \textbf{0.5} \\
\bottomrule
\end{tabular}
\end{table}

\subsection{Two Output Interfaces and Training}
\label{sec:interfaces}

In \emph{direct generation} the model writes a self-contained Python solver \texttt{solve(nx, ny)}; the system prompt
fixes conventions (cell-centred grid, outward flux sign, allowed libraries) but not the scheme. In \emph{structured
parsing} it emits a JSON specification (domain size, $K_{xx}$, $K_{yy}$ and $f$ as NumPy expressions, type and value
on each side) that a verified finite-volume solver executes; on the gold specifications this path passes 100\% of
every split (\emph{oracle}), so each of its failures lies in the specification the model writes. Solvers that follow the header
used by the training targets yield the same specification by static analysis. A failing solver is then a
\emph{numerical} error if its specification is correct and a \emph{physics} error if the specification is wrong but
the solver passes on the problem it specified.

Both interfaces are fine-tuned from Qwen3-8B~\cite{yang2025qwen3} with LoRA~\cite{hu2022lora} (rank 16, learning rate
$2\times10^{-4}$, effective batch 16, 250 optimiser steps, three seeds) on the same 2000 problems: code targets are
programmatically rendered solvers in two of three styles (4000 examples), each passing the verifier; specification
targets are the gold JSON (2000 examples, two epochs). Budgets match in steps and prompts (1.13M
tokens), while code targets hold 4.1$\times$ more tokens. Baselines are zero-shot and two-shot prompting
(two verified examples), Qwen3-32B, two OpenAI models (GPT-6 Luna, a budget-tier model, and GPT-6.2 Sol) and a
three-round execute-and-repair loop. Open models decode greedily with vLLM~\cite{kwon2023vllm} on single A100 GPUs;
closed models give one sample at the provider's default settings. We report Wilson 95\% intervals~\cite{wilson1927}
and exact McNemar tests~\cite{mcnemar1947} on paired outcomes.

\section{A Local 8B Model Writes Convergent Solvers}
\label{sec:e1}

\begin{table}[t]
\centering\scriptsize
\caption{Strict \pk{} (\%) on test-ID and test-OOD ($n=200$ each), paraphrased OOD ($n=154$) and the hand-written
set ($n=30$), and mean generated tokens on test-ID. SFT: mean$\pm$sd over three seeds (code SFT: P-OOD and hand
seed 0); +para/+CF: \Cref{sec:cf}, seed 0.}
\label{tab:pass}
\setlength{\tabcolsep}{5pt}
\begin{tabular}{@{}llrrrrr@{}}
\toprule
Model & Interface, training & ID & OOD & P-OOD & Hand & Tokens \\
\midrule
Qwen3-8B & code, 0-shot & 0.0 & 0.0 & 0.0 & -- & 2585 \\
 & code, 2-shot & 73.5 & 66.5 & 39.6 & 43.3 & 1194 \\
 & spec, 0-shot & 77.5 & 46.0 & 58.4 & 46.7 & 290 \\
 & spec, 2-shot & 79.5 & 65.0 & 66.2 & 73.3 & 260 \\
 & code, SFT & 99.7{\scriptsize$\pm$0.3} & 99.8{\scriptsize$\pm$0.3} & 94.8 & 70.0 & 1039 \\
 & spec, SFT & 99.8{\scriptsize$\pm$0.3} & 100.0{\scriptsize$\pm$0.0} & 96.3{\scriptsize$\pm$1.0} & 63.3{\scriptsize$\pm$5.8} & 262 \\
 & code, SFT + para & 99.5 & 99.5 & 97.4 & 63.3 & 1145 \\
 & code, SFT + CF & 99.5 & 100.0 & 97.4 & 66.7 & 1139 \\
\midrule
Qwen3-32B & code, 2-shot & 75.5 & 66.5 & 57.8 & 63.3 & 1184 \\
 & spec, 2-shot & 91.0 & 87.0 & 82.5 & 80.0 & 262 \\
\midrule
GPT-6 Luna & code, 0-shot & 92.5 & 86.5 & -- & 100.0 & 2449 \\
 & code, 2-shot & 86.5 & 83.5 & 90.3 & 96.7 & 1609 \\
 & spec, 2-shot & 100.0 & 100.0 & 98.1 & 96.7 & 296 \\
GPT-6.2 Sol & code, 2-shot & 100.0 & 99.5 & 99.4 & 93.3 & 1110 \\
 & spec, 2-shot & 100.0 & 100.0 & 100.0 & 100.0 & 220 \\
\midrule
Oracle & gold spec & 100.0 & 100.0 & 100.0 & 100.0 & -- \\
\bottomrule
\end{tabular}
\end{table}

Untuned, neither Qwen3-8B nor Qwen3-32B writes a single passing solver zero-shot (\Cref{tab:pass}; 32B: 0.0/0.0\%); the 8B model's programs crash in 76\% of
cases. The same 8B model parses 77.5\% of ID problems into a correct specification. With two examples, the
specification interface leads on test-ID (79.5 vs.\ 73.5\%, McNemar $p=0.04$), ties on OOD and
widens the lead on hand-written problems (73.3 vs.\ 43.3\%), at a fifth of the output length.
Of the 2-shot code failures on test-ID, 15 are purely numerical,
20 purely physics and 6 both. Delegating the numerics to a
verified solver removes the first group, and misread physics remains under both interfaces. Qwen3-32B writes code
no better than the 8B model (75.5/66.5\%) but parses better (91.0/87.0\%).

Fine-tuning on verified solvers solves the numerics: code SFT passes 99.7{\scriptsize$\pm$0.3}\% (ID) and 99.8{\scriptsize$\pm$0.3}\% (OOD), above every
untuned open configuration, in one local pass of 1039 tokens. A
three-round execute-and-repair loop with a truth-free self-convergence check raises the 2-shot 8B model only from
73.5 to 80.0\% on ID and from 66.5 to
68.0\% on OOD. The self-check catches crashes and inconsistent schemes, and a convergent
solver of the wrong problem passes it.

We give GPT-6 Luna and GPT-6.2 Sol the same prompts and examples (total API cost \$29). Sol writes a
passing solver for 100.0/99.5\% of ID/OOD problems, level with the fine-tuned 8B model, and Luna for
86.5/83.5\%. Luna's failing programs run and miss the verifier on problems it parses correctly, so its
errors are numerical, and three repair rounds raise it to 93.5/93.0\%. Sol
spends \$20.2 per thousand solved problems as a code writer and \$6.3 through the
specification interface; the 8B model runs on one local GPU with no API cost. The fine-tuned models lose accuracy as
the wording moves away from the generator: code SFT falls to 94.8\% on paraphrased OOD and to 70.0\%
on the hand-written problems, on which the GPT models pass 93--100\%. \Cref{sec:psgb} traces this gap to how the
model reads the physics and closes most of it.

\section{What the Trained Model Still Misreads, and How to Fix It}
\label{sec:psgb}

Every test problem comes from the same generator as the training data, so a model can pass the test set by reading
each physical fact from the phrase the generator always uses for it.

\subsection{A Minimal-Pair Benchmark}

\begin{table}[t]
\centering\scriptsize
\caption{\PSGB{} categories with one abridged focal sentence each (23 sub-types, 50 items per category).}
\label{tab:psgb-ex}
\setlength{\tabcolsep}{3pt}
\begin{tabularx}{\textwidth}{@{}l>{\raggedright\arraybackslash}X>{\raggedright\arraybackslash}X>{\raggedright\arraybackslash}X@{}}
\toprule
Category & Original ($o$) & Reworded, same physics ($i$) & Minimal edit, new physics ($c$) \\
\midrule
Sign & a well that removes 86 m$^2$/day & a supply well abstracts 86 m$^2$/day & a well that adds 86 m$^2$/day \\
Flux & water leaves across the south edge, 0.1 m/day & 0.1 m/day drains out along the south edge & water enters across the south edge \\
BC type & a lake fixes the head at 16 m & in full contact with a reservoir at 16 m & bounded by impermeable bedrock \\
Units & heads 26 ft (west), 35 ft (east) & 7.9248 m, 10.668 m & 26 m, 35 m \\
Spatial & gravel lens in the north-west quarter & upper-left quarter (north up) & south-west quarter \\
Math & $K=0.5(1+2\sin^2(\pi x/100))$ & $K=0.5(2-\cos(2\pi x/100))$ & $K=0.5(1+2\cos^2(\pi x/100))$ \\
Compose & impermeable except south (33 m) and north (39 m) & south, north at 33/39 m; others impermeable & except south and west \\
\bottomrule
\end{tabularx}
\end{table}

\paragraph{Construction.} Each \PSGB{} item is a full Darcy problem whose prompt contains one \emph{focal sentence}
(\Cref{tab:psgb-ex}). The reworded variant ($i$) restates that sentence with the same physics; the edited variant
($c$) changes it minimally so that the physics changes. Items are generated from templates with randomised geometry
and values and filtered numerically: the gold solver passes the verifier on $o$, $i$ and $c$, the $o$ and $i$
specifications are equal, and the reference solution of $o$ fails the verifier on $c$ and vice versa, so a model
that ignores the edit cannot solve both. We keep 50 items per category. The authors checked 28 items (four per
category) for whether the English states its specification, and GPT-6.2 Sol recovers every specification from the
text (below).

\paragraph{Metrics.} \emph{Semantic invariance} (SI) is the percentage of items for which the model solves both the
original and the reworded problem; \emph{counterfactual correctness} (CC) is the percentage for which it solves both
the original and the edited problem. Both require the original to be solved, so two consistent wrong answers score
zero. An answer to $c$ that passes on the \emph{original} physics has ignored the edit.

\begin{table}[t]
\centering\scriptsize
\caption{\PSGB{} counterfactual correctness per category and overall SI/CC (\%). Code and spec SFT: mean (sd for
overall) over three seeds; +para/+CF compare with code SFT seed 0 at the same data and step budget.}
\label{tab:psgb}
\setlength{\tabcolsep}{3.2pt}
\begin{tabular}{@{}lrrrrrrrrr@{}}
\toprule
& \multicolumn{7}{c}{CC by category} & \multicolumn{2}{c}{All} \\
\cmidrule(lr){2-8}\cmidrule(l){9-10}
Model & Sign & Flux & BC & Units & Spatial & Math & Comp. & SI & CC \\
\midrule
8B code 2-shot & 54 & 0 & 8 & 0 & 14 & 64 & 30 & 28 & 24 \\
8B spec 2-shot & 44 & 0 & 100 & 32 & 36 & 90 & 46 & 53 & 50 \\
8B code SFT & 2{\scriptsize$\pm$2} & 7{\scriptsize$\pm$5} & 95{\scriptsize$\pm$6} & 24{\scriptsize$\pm$2} & 35{\scriptsize$\pm$4} & 96{\scriptsize$\pm$0} & 56{\scriptsize$\pm$5} & 46{\scriptsize$\pm$1} & 45{\scriptsize$\pm$1} \\
8B spec SFT & 37{\scriptsize$\pm$8} & 15{\scriptsize$\pm$6} & 98{\scriptsize$\pm$2} & 20{\scriptsize$\pm$3} & 34{\scriptsize$\pm$3} & 95{\scriptsize$\pm$6} & 35{\scriptsize$\pm$14} & 52{\scriptsize$\pm$5} & 48{\scriptsize$\pm$4} \\
32B spec 2-shot & 96 & 16 & 100 & 14 & 60 & 100 & 82 & 69 & 67 \\
\midrule
8B code SFT, seed 0 & 4 & 4 & 98 & 24 & 38 & 96 & 58 & 45 & 46 \\
\quad + paraphrase & 80 & 84 & 100 & 26 & 70 & 96 & 82 & 82 & 77 \\
\quad + counterfactual & 96 & 78 & 100 & 72 & 72 & 96 & 96 & 85 & 87 \\
\midrule
Luna spec 2-shot & 94 & 100 & 100 & 100 & 100 & 100 & 100 & 99 & 99 \\
Sol spec 2-shot & 100 & 100 & 100 & 100 & 100 & 100 & 100 & 100 & 100 \\
\bottomrule
\end{tabular}
\end{table}

\begin{figure}[t]
\centering
\includegraphics[width=0.86\textwidth]{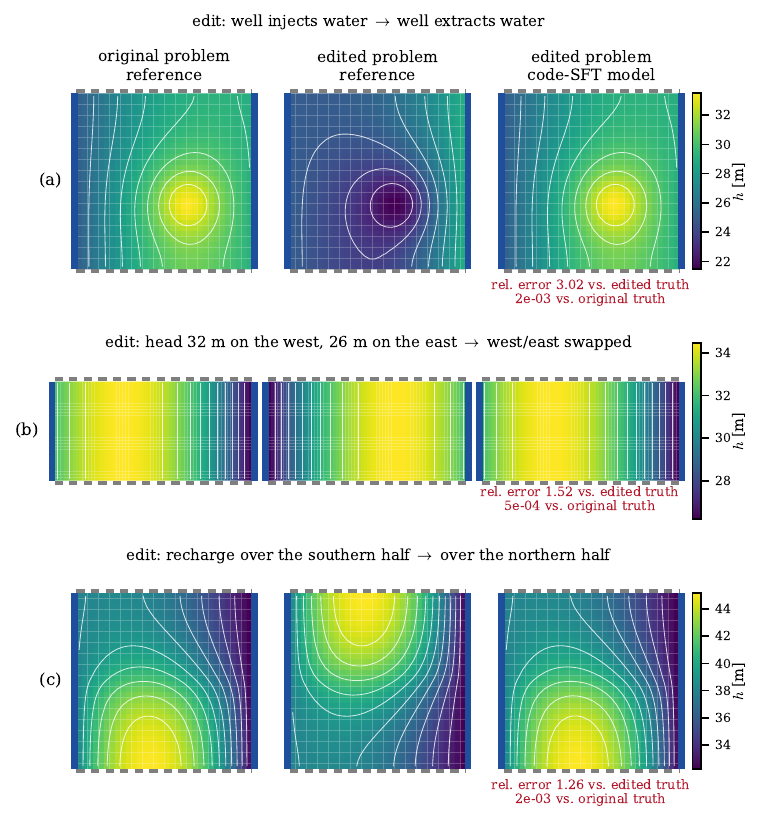}
\caption{Three \PSGB{} pairs (sign, spatial, composite) on which the code-SFT model solves the original problem. Left and middle: reference heads of the original and the edited statement. Right: head
computed by the model's solver for the edited statement, which reproduces the original problem.}
\label{fig:psgb-pairs}
\end{figure}

\paragraph{Results.} The code-SFT model, at 99.7{\scriptsize$\pm$0.3}\% on test-ID, reaches SI 46{\scriptsize$\pm$1} and CC
45{\scriptsize$\pm$1} (\Cref{tab:psgb}), below the untuned 2-shot specification interface (53/50), and
16{\scriptsize$\pm$2}\% of its answers to edited problems are correct for the unedited one. Spec SFT, trained on the
same problems, ends level with its 2-shot version. The failure is clearest for the source sign. Reading the
source term of both answers of each sign pair, the code-SFT model writes the same sign for the original and the
edited statement on 98\% of pairs, positive in both cases, whether the text says that a well
\emph{removes} or \emph{adds} water; both answers are right on 2\%. Negative sources are common in
training (550 of the 2000 problems have a net sink), but there the sign always appears in symbols:
``evaporation removes water at a rate of 0.12 (source term $f=-0.12$)'', and wells come with the rule ``counted
positive for injection and negative for pumping''. In \PSGB{} only the verb carries the sign. The model learned to
copy a sign written in symbols, and the test set cannot expose this because every test problem supplies that symbol.
In the three pairs of \Cref{fig:psgb-pairs}, the model's solver for the edited statement converges to the solution
of the original statement, with an error of order $10^{-3}$ against it, the size of the discretisation error.

Every open model scores low on categories that require applying a stated rule or doing arithmetic on the text.
For flux direction, the system prompt defines a negative outward flux as inflow, yet the 2-shot 8B model writes $+q$
for inflow on almost every item (CC 0); the main test set always states the direction in
convention-bearing words (``outward Darcy flux''), so the inversion never surfaces there. Unit conversion (feet to
metres, cm/day to m/day) stays below 35\% CC for all untuned Qwen models, Qwen3-32B included, while scale repairs
the sign (96) and the composite descriptions. The 2-shot code interface scores lowest overall because
of a programming error. \PSGB{} problems have constant coefficients, and the model, copying an example written for
variable conductivity, stores $K$ as a scalar and then indexes it, so 57\% of its answers crash.

\paragraph{The text carries the physics.} Through the specification interface the GPT models read the benchmark
almost perfectly (\Cref{tab:psgb}): Luna reaches SI/CC 99/99 and Sol
100/100, and both pass every test problem as well. At most 1\% of
their answers to edited problems ignore the edit (8B code SFT: 15\%). Two examples suffice to
solve \PSGB{} from the text, so the 8B model's gap comes from its training data.

\subsection{Repairing the Training Data}
\label{sec:cf}

If the code-SFT model misreads signs because its training text never varies the words that carry the physics, data
that vary them should help, and data in which a minimal edit changes the target solver should help more, as
counterfactually augmented data do in text classification~\cite{kaushik2020cad}. We replace 504 of the 2000 training
problems (1008 of the 4000 targets) by \PSGB-style items, 72 per category, and keep the target count, the 250 steps
and the seed. The items come from the \PSGB{} generator with a different seed and share no prompt with the benchmark;
one third of the phrasing templates of every sub-type, and three single-template sub-types entirely, never occur in
training, leaving 134 benchmark items with an unseen original/edited phrasing. The \emph{paraphrase} arm
pairs each original with its reworded variant (one problem, the same solver twice); the \emph{counterfactual} arm
pairs it with its edited variant (two problems, two different solvers). Every target is a verified solver of its own
statement.

Both arms close most of the gap and leave the numerics intact (\Cref{tab:pass,tab:psgb}). Test-ID, test-OOD and
paraphrased OOD stay at or above the code-SFT level, and the three recipes are within two problems of each other on
the hand-written set. Most of the gain comes from varied wording: the paraphrase arm raises SI from 45 to
82 and CC from 46 to 77 (119 pairs gained, 11
lost, McNemar $p<10^{-23}$), and the gain holds on held-out phrasings (CC 46 $\to$
73), so the 8B model learns to read sign words once its training text varies them. Minimal pairs
whose solvers differ gain another 47 CC pairs against 11 lost (CC 87,
$p<10^{-5}$; 79 on held-out phrasings), most of them where one word flips the answer.
Source-sign CC rises from 4 to 80 to 96, and
unit-conversion CC from 24 to 26 to 72; GPT-6.2 Sol reaches an
overall CC of 100. On the 30 hand-written problems, whose wording lies far outside the generator's
phrasing, the counterfactual model solves 66.7\% and Sol 93.3\%.

\section{Which Training-Target Errors Matter}
\label{sec:e4}

To measure what target verification protects against, we replace a fraction of the 4000 code targets by solvers
that run but fail the verifier, keeping problems, steps and seed. \emph{Numerical} corruptions render the gold
specification with a mutant scheme (arithmetic or point-sampled face conductivity, misplaced Dirichlet value,
node-centred grid); \emph{specification} corruptions render the correct scheme for a wrong reading (source or flux
sign, swapped boundaries, Dirichlet side read as no-flow, rescaled conductivity or head). Numerical corruptions are
small: the median error of a corrupted target is 0.022 of the head variation, against
1.8 for specification corruptions.

\begin{figure}[t]
\centering
\includegraphics[width=0.82\textwidth]{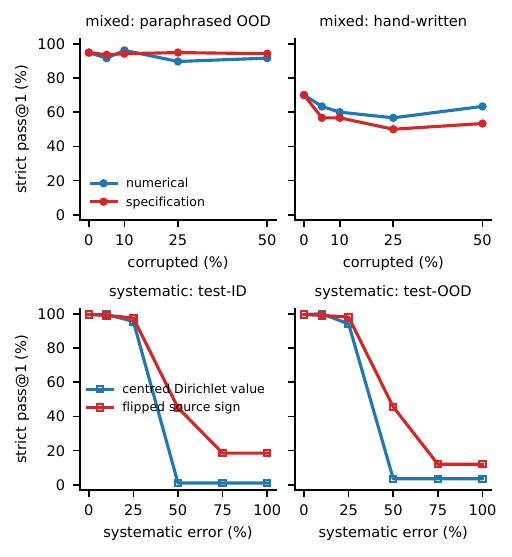}
\caption{\pk{} after replacing a fraction of the 4000 training targets by failing solvers. Top: mixed numerical
(blue) or specification (red) errors, on paraphrased OOD and hand-written problems. Bottom: one systematic error
(Dirichlet value at the cell centre; flipped source sign), on test-ID and test-OOD. Level 0 is code SFT; seed 0.}
\label{fig:corrupt}
\end{figure}

\paragraph{Mixed errors are absorbed.} When the corrupted targets carry errors of many types (5--50\%), test-ID and
test-OOD stay within one problem of level 0, up to half the targets being wrong: 99.3{\scriptsize$\pm$0.3} and 99.0{\scriptsize$\pm$0.5}\%
with 50\% numerical and 99.3{\scriptsize$\pm$0.3} and 99.7{\scriptsize$\pm$0.3}\% with 50\% specification corruption (three seeds),
against 99.5/99.5\% (\Cref{fig:corrupt}, top). The cost appears away from the training distribution:
numerical corruption lowers paraphrased OOD from 94.8 to 91.6\% at 50\%
($p=0.06$), and all eight corrupted arms fall below level 0 on the hand-written set.

\paragraph{Systematic errors are learned.} When every corrupted target carries \emph{one} error, the model follows the
majority (\Cref{fig:corrupt}, bottom). At 10 and 25\% both errors are nearly ignored (\pk{}
$\ge$94.0\%; correct source sign on at least 331 of the 340 ID/OOD problems with a source). At
50\% the cell-centre Dirichlet value takes over (1.0{\scriptsize$\pm$0.0}/3.3{\scriptsize$\pm$0.3}\%, three
seeds). The source sign splits at 50\% (43.7{\scriptsize$\pm$11.1}/45.7{\scriptsize$\pm$4.8}\%; correct sign on
86--149 of 340) and flips at 75 and 100\%, where 1 of 340 solvers has the correct sign and the remaining passes are
problems without a source. In the mixed arms each error type is a minority among the corrupted targets, so none
reaches this threshold. Target verification therefore has to catch generator bugs that affect a whole problem class
in the same way.

\section{Discussion and Conclusion}
\label{sec:discussion}

Two thousand convergence-verified solvers teach an 8B model a second-order finite-volume scheme that carries over
to held-out feature combinations and runs locally at the level of GPT-6.2 Sol. Its remaining errors come from the
fixed phrasing of the training text, and varied wording with minimal pairs removes most of them. For synthetic-data pipelines in
scientific computing we recommend four practices: verify every training target with an order-aware check, since
magnitude-only checks accept the subtle discretisation bugs that a template can repeat on every problem; vary the
language that carries signs, units, directions and boundary types; include minimal pairs whose target solvers
differ; and evaluate on minimal pairs as well as held-out generator problems, because \pk{} on the latter can
exceed 99\% while the model keys on surface cues. 
\paragraph{Scope.} The study covers one linear elliptic equation in 2D on rectangles, with OOD defined as held-out
combinations of seen ingredients, and open models from the Qwen3 family. Transient, nonlinear and 3D problems,
unstructured meshes and further systematic error types are the natural next steps; the verifier and the minimal-pair
construction carry over to any problem class with a trusted reference solver.

\paragraph{Code and data availability.} The problem generator, verifier, reference solver, \PSGB, training and test
data, training and evaluation scripts and figure scripts are available at\\
\url{https://github.com/Binyao111/right-numerics-wrong-physics}.

\subsubsection*{Disclosure of Interests.} The authors have no competing interests to declare that are relevant to the content of
this article.

\bibliographystyle{splncs04}
\bibliography{refs}

\end{document}